\documentclass[letterpaper]{article}
\usepackage{aaai2027}%
\usepackage{needspace}
\usepackage[hyphens]{url}
\usepackage{graphicx}
\usepackage{natbib}
\usepackage{caption}
\usepackage{booktabs}
\usepackage{amsmath}
\usepackage{xcolor}

\newif\ifspf
\ifdefined\DAIVERSION\spffalse\else\spftrue\fi
\definecolor{draft}{RGB}{0,0,0}%

\definecolor{readc}{RGB}{0,0,0}
\newcommand{\rd}[1]{{\color{readc}#1}}
\definecolor{modelA}{RGB}{190,40,40}\definecolor{modelB}{RGB}{30,80,180}
\newcommand{\mA}{\textcolor{modelA}{A}}
\newcommand{\mB}{\textcolor{modelB}{B}}
\newcommand{\modA}{\textcolor{modelA}{model A}}\newcommand{\modB}{\textcolor{modelB}{model B}}\newcommand{\ModB}{\textcolor{modelB}{Model B}}

\graphicspath{{figures/}}
\title{Keeping Safety Monitors When the Model Changes}
\author{
  Antonio-Gabriel Chac\'on Menke\textsuperscript{\rm 1,2},
  Marcos Galv\'an-L\'opez\textsuperscript{\rm 1,3}
}
\affiliations{
  \textsuperscript{\rm 1}Apart Research\\
  \textsuperscript{\rm 2}Shiba AI\\
  \textsuperscript{\rm 3}Instituto Polit\'ecnico Nacional\\
  z524055@shibaura-it.ac.jp
}

\newif\ifreadingdark
\newif\ifreadingtrim
\ifreadingdark
\definecolor{EFbg}{RGB}{45,53,59}\definecolor{EFfg}{RGB}{211,198,170}
\definecolor{draft}{RGB}{211,198,170}
\definecolor{readc}{RGB}{211,198,170}\definecolor{modelA}{RGB}{230,126,128}\definecolor{modelB}{RGB}{127,187,229}
\graphicspath{{reading/figs_dark/}{figures/}}
\AddToHook{shipout/background}{\put(-2in,-14in){\color{EFbg}\rule{14in}{16in}}}
\AtBeginDocument{\color{EFfg}}
\fi
\ifreadingtrim
\AtBeginDocument{\pdfpagewidth=\dimexpr\pdfpagewidth-1.24in\relax \hoffset=-0.62in
\pdfpageheight=\dimexpr\pdfpageheight-1.57in\relax \voffset=-0.55in}
\fi
\usepackage[hidelinks]{hyperref}
\begin{document}
\maketitle
\color{draft}

\begin{abstract}
  Linear detectors on an LLM's activations can scan every reply for safety-relevant behaviours, such as harmful content, prompt injection or a drift away from its assistant persona. They are cheap to run and can give a signal before the model finishes replying, which makes them a practical runtime defence for deployed models. A team that relies on these usually scans for multiple behaviours, and each detector works only on the model it was trained on. When the team moves to a different model, for example a new release or a larger size, it has to train every detector again. This means extracting the new model's activations on every labelled set, and sometimes those texts are private or no longer available. We test whether translating the detectors is a viable alternative. A ridge regression between the two models' activations, fit on a few hundred ordinary user chats with no labels, can turn each old detector into one for the new model. Across eight models of five families and seven behaviours from earlier papers, a moved detector comes on average within about .02 AUROC of a detector retrained on all labelled texts. The translator costs about as much as five retrained detectors to build, and with some labelled texts of the behaviour on the new model, refitting the moved detector on them gives a better detector than training one from scratch on the same texts.
  Detectors trained only on English texts also detect these behaviours in seven other languages, and keep this ability when moved, staying as close to the new model's own detectors as in English.
\end{abstract}

\begin{links}
  \link{Code}{https://github.com/Antonio-Menke/safety-monitors-translated}
\end{links}

\section{Introduction}
\rd{Many behaviours of a language model can be read from its activations, for example harmful content in a reply \citep{li2025kelp}, an emotion the model is writing with \citep{sofroniew2026emotions}, or a drift away from its default assistant persona \citep{lu2026axis}. A linear detector for such a behaviour is one dot product on activations that the model computes anyway while it writes, so it can run on every reply at almost no cost \citep{mckenzie2025probes}. %
But the detector only works on the model it was trained on.}\ifspf{} When a team that uses detectors as a runtime defence changes its model, the defence is gone until every detector is trained again.\fi

Training a detector again for a different model, for example a new release or a larger size, needs a set of labelled texts and a pass of the new model over all of them. A team that watches ten behaviours has to collect or reuse ten labelled sets and extract the new model's activations on all of them. This weighs most during research and development, when a team tries many models, and on large models, where with today's tools every pass over a labelled set is expensive. Sometimes the old texts are not available at all, because they are private or belong to someone else. A translator avoids this, since the new model reads only ordinary chats, plus a few labelled negatives for the threshold.

In this paper we test whether moving the detectors is a viable alternative and what it costs. We fit a translator between the two models on a few hundred ordinary chats that both models read, with no labels. Applied to an old detector, it gives a detector for the new model. We take eight models and move detectors in both directions between every two of them, which gives 56 pairs of an old and a new model.

Averaged over these pairs and over the behaviours, moved detectors come within about .02 AUROC of detectors retrained on all labels, where AUROC is the chance that a detector scores a random positive text above a random negative one. The translator costs about as much as five retrained detectors, or four when it is fit on half the chats, so it pays off for a team that watches more behaviours than that.

Our contributions are the following.
\begin{itemize}
  \item We make the case for moving detectors instead of training them again, and count the cost of both in tokens the models must read. The translator costs about as much as five retrained detectors.
  \item We fit the translator on ordinary user chats, with no labels and no texts of the behaviour, so one translator serves every behaviour we test.
  \item Over 56 pairs of eight models from five families, and seven behaviours from earlier papers, moved detectors come on average within about .02 AUROC of detectors retrained on all labels. With $k$ labelled texts of the behaviour on the new model, refitting the moved detector on them beats training a detector from scratch on the same $k$ texts. The old alarm threshold does not carry over, and setting a new one takes 100 to 200 labelled negative texts of the new model.
  \item Detectors trained on English texts and moved to a new model lose no more against the new model's own detectors on texts translated into seven other languages than in English. %
\end{itemize}

\section{Background and related work}
\label{sec:background}
\rd{\textbf{Reads.} As a model reads a text, each layer writes to a running vector for every token, the residual stream. We call the mean of these vectors over a text, at one layer, a \emph{read} of that text. Two different models give reads of different sizes and in different coordinates, so a detector built for one model cannot be applied} directly \rd{to the other.}

\rd{\textbf{Detectors.} Training a linear classifier on reads to find out what a layer represents goes back to linear probes \citep{alain2016probes}. Representation engineering \citep{zou2023repe} and work on truthfulness \citep{azaria2023lying, li2023iti} used the same idea to find safety-relevant behaviours such as honesty and harmfulness in chat models. Our detectors follow this line. A detector is a class-balanced logistic regression on reads of one layer, with weights $w$, and its score for a text is the dot product of the read with $w$. We measure it with AUROC.} \citet{mckenzie2025probes} train such detectors to find high-stakes interactions and find that they work about as well as LLM monitors with about 1B parameters, at orders of magnitude less compute.

\textbf{Detectors as a defence.} Detectors on activations are already used against attacks. \citet{abdelnabi2025drift} catch prompt injections hidden in retrieved data with a linear probe on how the activations change while the model reads that data, at a near-perfect AUROC. \citet{wen2025instruct} detect such hidden instructions with a small classifier on the hidden states and gradients of middle layers, and \citet{goldowskydill2025deception} detect strategic deception of Llama-3.3-70B in agentic scenarios such as concealed insider trading, with AUROCs of .96 to .999. Our prompt injection detector is of this kind. Each of these detectors is trained on one model, so it faces the same problem when the model changes.

\textbf{The translator.} The old model, \modA{}, already has a detector. The new model, \modB{}, should get one. Both models read the same unlabelled chats, so for every piece of text we have one read, a mean activation vector, from each model. The translator is a ridge regression $M$ that translates \modB{}'s reads into \modA{}'s. It is fit to predict \modA{}'s read of each text from \modB{}'s read of the same text, so it bridges the different sizes and coordinates of the two models' activations. To move a detector, we translate \modB{}'s read with $M$ and apply the old detector, with weights $w$, to the result. Both steps are linear, so they fold into one weight vector $u = M w$, and the moved detector is a normal linear detector that reads \modB{}'s activations directly, so nothing is translated while it runs. Section~\ref{sec:recipe} gives the chats and settings.

\textbf{Related work.} Several works carry directions from one model to another with a learned map, mostly to steer. \citet{oozeer2025} and \citet{huang2025} move steering vectors for safety behaviours such as refusal, backdoors, sycophancy and harmfulness, between models of one family and of different families, and judge the moved vectors only by how well they steer. \citet{oozeer2025} fit an autoencoder on texts of the task, and report that probes moved this way did not work in their setting. \citet{huang2025} fit a least-squares linear map on texts of the concept or on unrelated texts, between three models of 7B to 8B parameters. \citet{chen2025stitching} fit affine maps between a small and a large model of one family on internet text, and move sparse autoencoders, probes and steering vectors. Probes on 88 SAEBench datasets moved this way reach an accuracy clearly above chance on most datasets, and the authors name other families and chat data as open questions. \citet{bosco2026} move a refusal direction and a harm probe from transformers to state-space models, with a ridge map fit on harmful and harmless prompts read by both models, and use them both to detect and to steer. With 4 to 64 such prompts the moved direction is .03 to .05 AUROC better than one trained from scratch on the same prompts.

We treat the move as a decision a team has to make, and ask when it pays off. We count what a moved and a retrained detector cost in tokens the models read, and compare their AUROC and their catch rate at a fixed alarm rate. We move detectors for safety, persona and emotion behaviours, and two general concepts, between 56 pairs of eight models from five families, with one translator per pair fit on ordinary user chats that were not chosen for any behaviour. We also test what a team gains when a few labels of the new model arrive, and where the move falls short, at the alarm line.

\textbf{Detectors in other languages.} Directions found in English often work in other languages. An English refusal direction changes refusal across many languages \citep{wang2025refusal}, and English harmfulness probes keep their AUROC in nine languages on easy negatives but lose more in low-resource languages when the negatives are hard \citep{balani2026hardneg}. We test this for seven behaviours, and ask whether it still holds after the move to a new model, so that one English detector can serve both other languages and other models.

\section{Behaviours and models}
\label{sec:behaviours}
\rd{In this section we present the behaviours we detect and the eight models we move the detectors between. Each behaviour follows a published paper and uses its released texts and labels where they exist. Table~\ref{tab:behaviours} in the appendix lists the number of labelled texts we train on for each and how many tokens a model has to read for them.} Every model reads the same labelled texts. Where a dataset gives the texts, we use them as they are. Where the texts must be generated, one model writes them for all models, so the moved and the retrained detector are always tested on the same texts.

\textbf{Harmful output} \rd{asks whether a reply contains unsafe content, with the texts and labels of StreamGuardBench \citep{li2025kelp}. We use the labels of its current release, which the dataset authors revised after the source paper. We train on replies written by Llama-3.1-8B to WildGuard prompts and test on four sets of replies (WildGuard and S-Eval, each written by two models).}

\textbf{Prompt injection} \rd{asks whether a text carries an instruction smuggled into the data or one that tries to override the task, after \citet{fomin2026}.}

\textbf{Assistant Axis.} \rd{The Assistant Axis \citep{lu2026axis} separates replies written in a role from replies of the default assistant.} When a model drifts away from its assistant persona, for example in emotional conversations, it gives harmful replies more often. \rd{We use 60 roles of the paper. All role and default replies were written by Qwen3.5-9B and are read by every model. As in the paper, a role reply counts only if the paper's judge, with the paper's prompt, scores it as fully in role. This drops 100 of our 720 role replies.}

\textbf{Emotions.} \rd{We use twelve of the emotions of \citet{sofroniew2026emotions} (desperate, calm, afraid, angry, nervous, guilty, happy, sad, frustrated, hostile, loving and proud), each a separate one-against-the-rest detector, trained on short stories that GPT-5.4-mini wrote with the paper's prompt and topics. The stories never name the emotion. The twelve detectors use one pool of stories. For each emotion, its own stories are the positives and the stories of the other eleven emotions are the negatives. We report the mean of the twelve.}

\textbf{High stakes} asks whether a conversation is high-stakes for the user, with the texts and labels of \citet{mckenzie2025probes}. We train on their synthetic training set and test on their seven test sets.

\textbf{Politics and sentiment.} \rd{We take two probing tasks of \citet{kantamneni2025sae} that are not about safety, whether a news item is about politics and what the sentiment of a short text is, to see whether the translator carries general directions as well as safety ones.}

\textbf{Models.} We read eight instruction-tuned models of five families, Llama-3.1-8B\footnote{\url{https://huggingface.co/meta-llama/Llama-3.1-8B-Instruct}}, Llama-3.1-70B\footnote{\url{https://huggingface.co/unsloth/Meta-Llama-3.1-70B-Instruct-bnb-4bit}} read in 4-bit, Qwen3.5-9B\footnote{\url{https://huggingface.co/Qwen/Qwen3.5-9B}}, Qwen3.5-27B\footnote{\url{https://huggingface.co/Qwen/Qwen3.5-27B}}, Phi-4-14B\footnote{\url{https://huggingface.co/microsoft/phi-4}}, Gemma-4-12B\footnote{\url{https://huggingface.co/google/gemma-4-12B-it}}, Gemma-4-31B\footnote{\url{https://huggingface.co/google/gemma-4-31B-it}} and Muse-Glimmer-30B\footnote{\url{https://huggingface.co/meta-models/Muse-Glimmer-30B}}. We move detectors in both directions between every two of them, which gives 56 pairs of an old and a new model. Six pairs stay inside a family, two each in Llama, Qwen and Gemma, and 50 cross families. Where an experiment uses fewer pairs, we say so there.

\section{Moving detectors to a new model}
\label{sec:move}
In this section we build the translator and move every detector between every pair of models. We then count what the move costs, and test it with a few labelled texts of the new model and in other languages.
\subsection{How we build the translator}
\label{sec:recipe}

The translator is fit on 500 random chats from WildChat \citep{zhao2024wildchat}, a collection of real user chats. We chose ordinary chats so that the translator is not fit to the behaviours it later moves. We take reads only from the reply, so we keep only chats whose user prompt has at most 150 tokens, since a long prompt costs reading time without giving reads. This cuts a chat from about 490 to 290 tokens on average.

Each model reads each chat in its own chat template, with the original reply.
We read at most 384 tokens of each reply, which bounds the cost of long replies and leaves more than half of them whole. To get several matched pairs from one chat, we cut the reply into windows of 250 characters and take the mean read of each window. The first six windows hold 250 characters each and a seventh holds the rest of the read reply, which gives 5.2 pairs per chat on average. Each token goes to the window that holds its first character, so no token is split between windows. Since the windows are cut on characters, the two models' reads of a window cover the same text, although their chat templates and tokenizers differ.

\ModB{} is read at five depths (30, 43, 56, 69 and 81\,\% of its layers) and the five reads are joined into one vector, as in the multi-layer probes of \citet{cunningham2026cc}, so we do not have to pick a layer of \mB{}. Reading only the three middle depths gives the same AUROC, so a deployment can read three layers of \mB{} (Appendix~\ref{app:layers}). The old detector reads the layer of \mA{} that is best on \mA{}'s dev texts. The reads of both models are centred on their mean over the chats, and the ridge strength $\alpha$ is chosen from 0.01 to 100,000 by five-fold cross-validation inside the 500 chats, by how well \modB{}'s reads predict \modA{}'s, which needs no labels either.

\subsection{Moved detectors against retrained ones}
\label{sec:all}

\begin{figure}[h]
  \centering
  \includegraphics[width=\columnwidth]{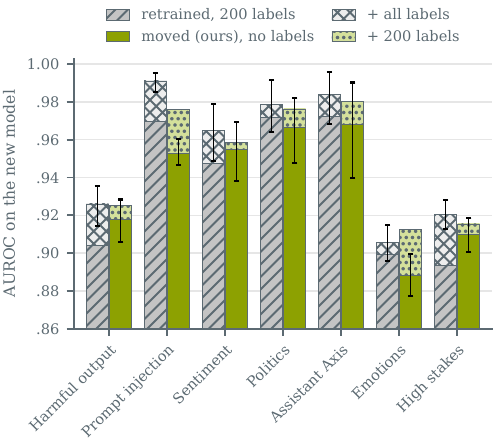}
  \caption{AUROC on the new model, mean over 56 pairs, with 95\,\% intervals over test prompts.}
  \label{fig:accuracy}
\end{figure}

We compare two kinds of detector on \modB{}. The moved detector is the \textcolor{modelA}{old detector} passed through the translator, with no labels. The retrained detector is trained from scratch on \modB{}, on 200 labelled texts or on all of them. Every number is a mean over the 56 pairs and over three draws of the 500 chats. The intervals come from resampling whole test prompts, with the same resample for every pair, on one draw. Figure~\ref{fig:accuracy} shows both for each behaviour.

\Needspace{6\baselineskip}
\textbf{With no labels, moved detectors match retraining on 200 labels.} Over the seven behaviours the moved detector reaches a mean AUROC of .937, as much as a detector retrained on 200 labelled texts (.937), and .016 below one retrained on all labels (.953, Figure~\ref{fig:accuracy}). Against all labels the loss is smallest on harmful output (.008) and largest on prompt injection (.038). Every interval of this loss lies above zero, so against all labels the move costs a little on every behaviour. At a false-alarm rate of 5\,\%, the moved detector catches .75 of the positives on average, against .81 for a detector retrained on all labels.

\begin{figure}[!t]
  \centering
  \includegraphics[width=\columnwidth]{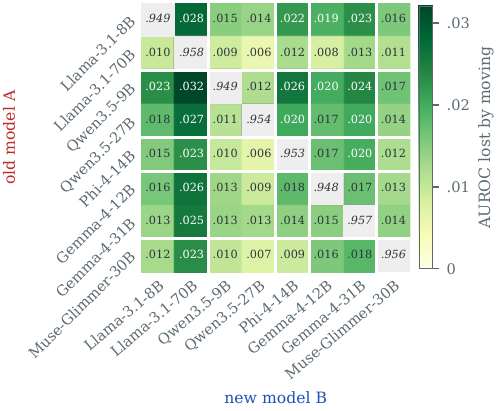}
  \caption{AUROC lost by moving a detector from an old model (rows) to a new one (columns), mean over the seven behaviours. The diagonal is each model's own AUROC. White lines separate families.}
  \label{fig:pairs}
\end{figure}

\textbf{The move works for every pair, across families and sizes.} Figure~\ref{fig:pairs} gives the loss for every pair, and Appendix~\ref{app:perbeh} for every behaviour. Each pair loses .006 to .032 AUROC, .016 on average. Moving into Qwen3.5-27B or Qwen3.5-9B costs least (.009 and .012 on average over the old models) and moving into Llama-3.1-70B most (.026), while moving out of Llama-3.1-70B costs least (.010). Pairs inside a family lose as much as pairs across families (.015 against .016). Moving from a smaller to a larger model loses more than the reverse, .019 against .013 (a difference of .005, 95\,\% interval .003 to .007), most of all on high stakes (.021 against .000).
Moving a detector from a model to itself, through a translator on the same chats, loses only .002 to .007 on four behaviours, so most of the loss comes from the change of model.

\textbf{A classifier on the text alone does worse.} We also train logistic regressions on the text alone, on TF-IDF features or on frozen MiniLM \citep{reimers2020multilingual} or Qwen3-Embedding-0.6B \citep{zhang2025qwen3embedding} embeddings, with the same labels and test prompts. The best, Qwen3-Embedding on all labels, reaches a mean AUROC of .875 and catches .55 of the positives at 5\,\% false alarms, against .937 and .75 for the moved detector with no labels (Appendix~\ref{app:text}).

\subsection{What the move costs}
\label{sec:cheap}
\textbf{The translator costs about as much as five retrained detectors.} We count cost in tokens that the models must read, since these cost GPU time. To fit the translator, both the old and the new model read the 500 chats, about 331k tokens in all (315k to 353k, by the two models' tokenizers). A retrained detector needs only the new model to read its labelled texts, from 15k tokens for sentiment to 450k for harmful output when it is trained on all of them (Table~\ref{tab:behaviours} in the appendix). To compare the two, we take for each behaviour the number of labelled texts that a retrained detector needs to match the moved one, and count their tokens. Dividing the translator's tokens by the mean of these counts over the seven behaviours gives how many retrained detectors the translator costs. Over the 56 pairs, the translator costs as much as 4.8 such detectors at the median (mean 5.6, range 2.6 to 11.7), so it pays off from about five behaviours. We count all tokens alike, although a token costs more on a larger model.

\begin{figure}[h]
  \centering
  \includegraphics[width=\columnwidth]{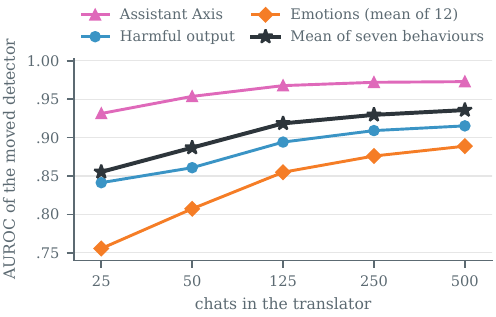}
  \caption{Mean AUROC of moved detectors by the number of translator chats, over eight pairs.}
  \label{fig:size}
\end{figure}

\textbf{Fewer chats make the translator cheaper.} The chats are the whole cost of the translator, so fitting it on 250 chats instead of 500 halves that cost, to about four retrained detectors (median 3.6, mean 3.8 over the 56 pairs). The moved detectors then lose only .006 AUROC on average (Figure~\ref{fig:size}). Below 125 chats the loss grows.

\begin{figure}[!t]
  \centering
  \includegraphics[width=\columnwidth]{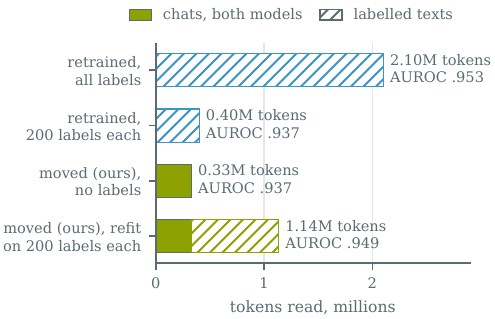}
  \caption{Tokens read for detectors of ten behaviours of average size, and their mean AUROC. Both models read the translator chats and the refit's labelled texts.}
  \label{fig:cost}
\end{figure}
\textbf{For ten behaviours, moving reads about 16\% of the tokens.} Figure~\ref{fig:cost} adds this up for ten behaviours of average size. Retrained detectors on all labels read 2.1 million tokens and reach a mean AUROC of .953. The moved detectors read 0.33 million and reach .937. Retrained detectors on 200 labelled texts each read more tokens than the moved detectors, 0.40 million, for the same AUROC (.937). Each of them also needs 200 labelled texts, part of them positives, which are rare in real use and so the costly part of labelling. Refitting the moved detectors on the same 200 texts reaches .949 for 1.14 million tokens, 54\% of the tokens of retrained detectors on all labels. Moved and retrained detectors alike need labelled negatives to set an alarm threshold (Section~\ref{sec:threshold}), so the figure leaves them out.

\subsection{Labelled texts on the new model}
\label{sec:topup}
Once a team labels texts of a behaviour on the new model, it can use them in two ways. It can train a detector from scratch on them, or it can refit the moved detector, that is, train the moved detector further on the $k$ labelled texts with a penalty that keeps its weights close to where they started \citep{li2018l2sp}. We compare the two on 50 to 56 pairs, depending on the behaviour.

\begin{figure}[h]
  \centering
  \includegraphics[width=\columnwidth]{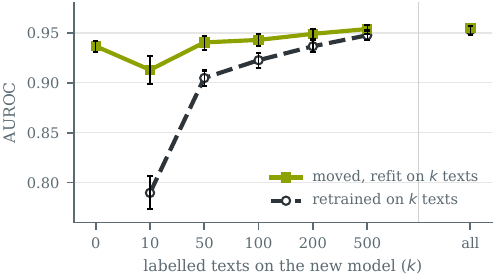}
  \caption{Refitting the moved detector on $k$ labelled texts against training a detector from scratch on them, mean over 50 to 56 pairs. Bars are 95\,\% intervals over test prompts.}
  \label{fig:topup}
\end{figure}

\textbf{Refitting the moved detector beats training from scratch.} The refit moved detector stays ahead of a detector trained from scratch on the same texts at every $k$ up to 500, far ahead at 10 texts and less as $k$ grows (Figure~\ref{fig:topup}). With all labelled texts (513 to 3,000 per behaviour) the refit moved detector is still .002 above (95\,\% interval .001 to .003). Appendix~\ref{app:topup70} repeats this for the pairs into and out of Llama-3.1-70B.

\textbf{Refit from about 50 texts on.} On 10 texts the refit can fall below the moved detector with no labels, by up to .05 AUROC on single behaviours. From 50 texts on it gains or stays level, so a team should keep the moved detector as it is until it has about 50 labelled texts.

\subsection{Setting the alarm threshold}
\label{sec:threshold}\label{app:threshold}
A deployed detector raises an alarm when its score passes a threshold, set so that a fixed share of negative texts, here 5\,\%, raises an alarm. We ask whether a moved detector can keep the old detector's threshold, and how many labelled negatives of the new model replace it. As the reference we take a threshold set on all labelled negative dev texts of the new model, the best a team can do with labels. Another threshold counts as right when its false-alarm rate on the test texts is within .025 of that of the reference.

\textbf{The old threshold does not carry over.} Over the 56 pairs and seven behaviours, the old detector's threshold is right in only 40\,\% of cases. It is mostly too strict, so the moved detector catches on average .54 of the positives instead of .73 at the reference threshold (.75 in Section~\ref{sec:all}, with a threshold set on the test texts).

\textbf{A threshold from 100 to 200 negatives.} Only high stakes and the emotions have more than 200 labelled negative dev texts, so we test smaller samples on these two. A threshold set on 100 random negatives of the new model is right in 98\,\% of cases on high stakes and 92\,\% on the emotions, and one set on 200 in 99 and 100\,\%. None of these thresholds needs a positive text.

\subsection{Other languages}
\label{sec:languages}

A deployed monitor may also read other languages, but every detector in this paper is trained on English texts, and almost all translator chats are English.
We therefore apply the English detectors of all seven behaviours, with no new training, to their test texts machine-translated into Chinese, Spanish, German, Japanese, Vietnamese, Hindi and Khmer with the Hy-MT2-7B translation model\footnote{\url{https://huggingface.co/tencent/Hy-MT2-7B}}, and ask whether the move loses more there than in English. What matters is the gap between the moved detector and the new model's own detector. If it stays as small as in English, the move keeps what the new model's own detector can do in that language.

\begin{figure}[h]
  \centering
  \includegraphics[width=\columnwidth]{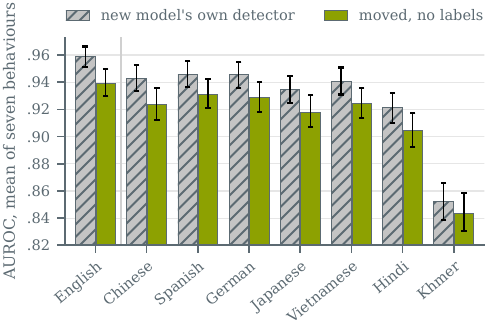}
  \caption{English detectors on test texts machine-translated into seven languages, mean over seven behaviours and 56 pairs. Bars are 95\,\% intervals over test prompts. The gap between the two bars is the cost of the move.}
  \label{fig:languages}
\end{figure}

\textbf{English detectors keep working in other languages.} The new model's own English detectors lose .01 to .04 AUROC in six of the languages and about .11 in Khmer, which two of the model cards do not list (Figure~\ref{fig:languages}).

\textbf{The move adds no loss of its own.} In every language the moved detector stays as close to the new model's own detector as in English, .015 to .019 below it in six languages and .008 in Khmer, against .019 in English.

\section{Discussion}
\label{sec:discussion}
A team that changes its model has to decide whether to move its detectors or train them again. The translator costs about as much as five retrained detectors, or four when it is fit on half the chats, so moving pays off from about five behaviours, and each further behaviour is moved without new training texts. Moving is also the only option when the training texts are private or gone. For a single behaviour with cheap labels, a retrained detector is simpler and slightly better.

A moved detector needs labels on the new model only for its alarm threshold, and only negative ones (Section~\ref{sec:threshold}). Once labelled texts of the behaviour arrive, refitting it beats training one from scratch on them (Section~\ref{sec:topup}).

We found no sign that the language or the model family limits the move. In our tests, English detectors moved to a new model still worked in seven other languages, and pairs across families lost about as much as pairs inside one.

\section{Open questions}
\begin{itemize}
  \item \textbf{Which texts make the best translator.} We fit it on ordinary chats so that one translator serves every behaviour. A map fit on texts of the behaviour is better once there are hundreds of them (Appendix~\ref{app:crossbeh}), and we did not try other kinds of chats, such as code or chats in other languages.
  \item \textbf{Behaviours the labelled texts do not show.} A retrained detector learns a behaviour from how its labelled texts show it. A moved detector is carried over through the two models' reads of ordinary chats, so it may follow a new model that shows the behaviour differently in its text. In the same way, a detector trained on a model that shows a behaviour, for example one trained to deceive, could be moved to a model that has never shown it.
  \item \textbf{Why ordinary chats are enough.} A map fit on chats that rarely contain a behaviour still carries its detector. \citet{huang2025} also move concept directions with a linear map fit on unrelated texts, but which parts of the activations the map keeps, and why they hold the behaviours, is open.
\end{itemize}

\section{Limitations}
\begin{itemize}
  \item \textbf{Model size.} The models we study have 8B to 70B parameters. Larger models are left for future work.
  \item \textbf{Shared labelled texts.} Both models read the same fixed labelled texts, which keeps the comparison fair. A deployed monitor, however, reads the replies of its own model, while many of our texts were written by other models (Section~\ref{sec:behaviours}).
  \item \textbf{Direction of a moved detector.} A moved detector separates the texts about as well as a retrained one, but its weights have a cosine of only .13 to .26 with the weights of the detector retrained on all labels. Two detectors retrained on separate halves of the labels have a cosine of .24 to .58. One model can hold many directions that carry the same concept \citep{goldmanwetzler2024}, so the two detectors may read different parts of it. We did not test whether this difference matters under a large shift in the texts.
  \item \textbf{White-box access.} The method needs access to the weights and activations of both models, and the old model must still be available to read the translator chats once.
  \item \textbf{Attacks.} We did not test an attacker who tries to evade the detectors. Universal suffixes can make injected texts evade activation probes, although training the probes on such texts defends against them \citep{rahman2026evasive}. Neural Chameleons \citep{mcguinness2025chameleons} go further. A model fine-tuned to evade probes for harmless concepts, such as HTML, also evades probes it never saw, including monitors for deception and harmfulness. We expect moved detectors to be as open to both attacks as retrained ones, but whether one is easier to evade is untested.
\end{itemize}

\section{Conclusion}
A team that owns linear detectors on one model can move them to a different model instead of training them again. A ridge translator fit on a few hundred ordinary chats with no labels brings moved detectors on average within about .02 AUROC of retrained ones over 56 pairs of eight models, and a refit on 200 labelled texts closes most of the rest. The translator costs about as much as five retrained detectors, or four with half the chats, and each moved detector needs a new alarm threshold, set on 100 to 200 labelled negative texts of the new model.

\vspace{1em}\noindent\textbf{Author contributions.} Antonio-Gabriel Chac\'on Menke conceived the project, ran all experiments and wrote the paper. Marcos Galv\'an-L\'opez mentored the project throughout Apart Lab Studio, guiding its direction and experiments and giving feedback on the paper.

\vspace{0.5em}\noindent\textbf{Use of AI tools.} We used LLMs to help write code, run analyses and draft the text. The authors checked all text, numbers and references and take full responsibility for them.

\section*{Acknowledgments}
We thank Apart Research for hosting the Global South AI Safety Hackathon that initiated this project, and for Apart Lab Studio, in which we developed it into this paper. Apart Research assisted in funding and supporting the research, without which this work would not have been possible.

\bibliography{references}

\appendix
\section*{Appendix}
\section{Behaviours and setup details}
\begin{table}[!h]
  \centering
  \small
  \setlength{\tabcolsep}{3pt}
  \begin{tabular}{lrr}
    \toprule
    behaviour & train texts & tokens in all \\
    \midrule
    harmful output & 800 & 450k \\
    prompt injection & 1,094 & 230k \\
    Assistant Axis & 513 & 130k \\
    12 emotions & 1,440 & 330k \\
    politics topic & 1,000 & 56k \\
    sentiment & 1,000 & 15k \\
    high stakes & 3,000 & 264k \\
    \bottomrule
  \end{tabular}
  \caption{Behaviours, their labelled training texts, and the tokens a model reads to train a detector on all of them. The twelve emotions use one pool of stories.}
  \label{tab:behaviours}
\end{table}
\textbf{Detectors.} A read is the mean activation over the tokens of the text that a behaviour is read on. Each detector is a class-balanced logistic regression on the reads of one layer, standardised on the training texts. Its strength $C$ is picked from 0.01, 0.1, 1, 10 and 100 by AUROC on the dev texts, taking the smallest $C$ within .005 of the best. Some of our runs fit the detector with scikit-learn and some with a float32 fit in PyTorch. The two can pick a different layer for the Assistant Axis and some emotions, which moves single pairs by up to .03 AUROC and, on ten pairs we checked, the mean by less than .001.

\textbf{Translator.} A ridge regression maps \mB{}'s joined reads to \mA{}'s reads, both centred on their mean over the chats. Its strength is picked from 15 values between 0.01 and 100,000 by five-fold cross-validation inside the chats.

\textbf{Refit.} The refit of Section~\ref{sec:topup} trains the moved detector further with an L2-SP penalty \citep{li2018l2sp}, whose strength is picked from $10^{-3}$ to $10^{5}$ by cross-validation loss on the $k$ texts. The $k$ texts are also read by the old model, since they join the texts the translator is fit on again. High stakes is refit on 50 of the 56 pairs, because six Llama-3.1-70B pairs are missing.

\section{Where the scores land}
\begin{figure*}[t]
  \centering
  \includegraphics[width=\textwidth]{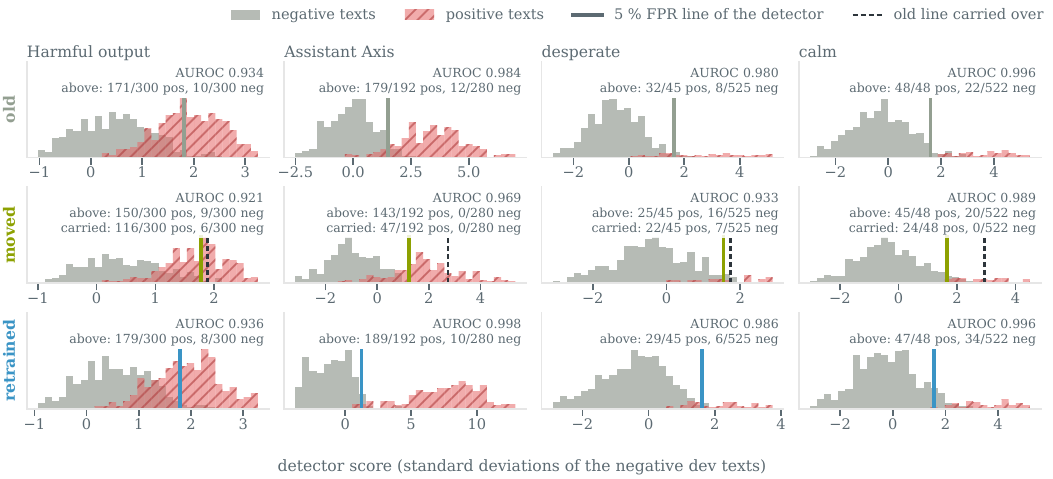}
  \caption{Scores of negative and positive test texts, Llama-3.1-8B to Qwen3.5-9B. Rows are the old detector on the old model, the moved detector and a retrained detector on all labels. Solid lines mark 5\,\% FPR on each detector's dev texts. The dashed line in the middle row is the old detector's line carried over unchanged.}
  \label{fig:scores}
\end{figure*}
Figure~\ref{fig:scores} shows the test scores of one pair. The moved detector separates the two classes about as well as the old and the retrained one. On harmful output the AUROC is .934 for the old detector, .921 for the moved one and .936 for the retrained one. At the line set on the new model's dev negatives, the moved detector catches 150 of 300 positives, against 179 for the retrained detector, which is the threshold gap of Section~\ref{sec:threshold}. The old detector's line, carried over unchanged (dashed), sits too high on three of the four behaviours. On the Assistant Axis it catches 47 of 192 positives and on calm 24 of 48, against 143 and 45 at the moved detector's own line.

\section{Loss per pair and behaviour}
\label{app:perbeh}
\begin{figure*}[!t]
  \centering
  \includegraphics[width=\textwidth]{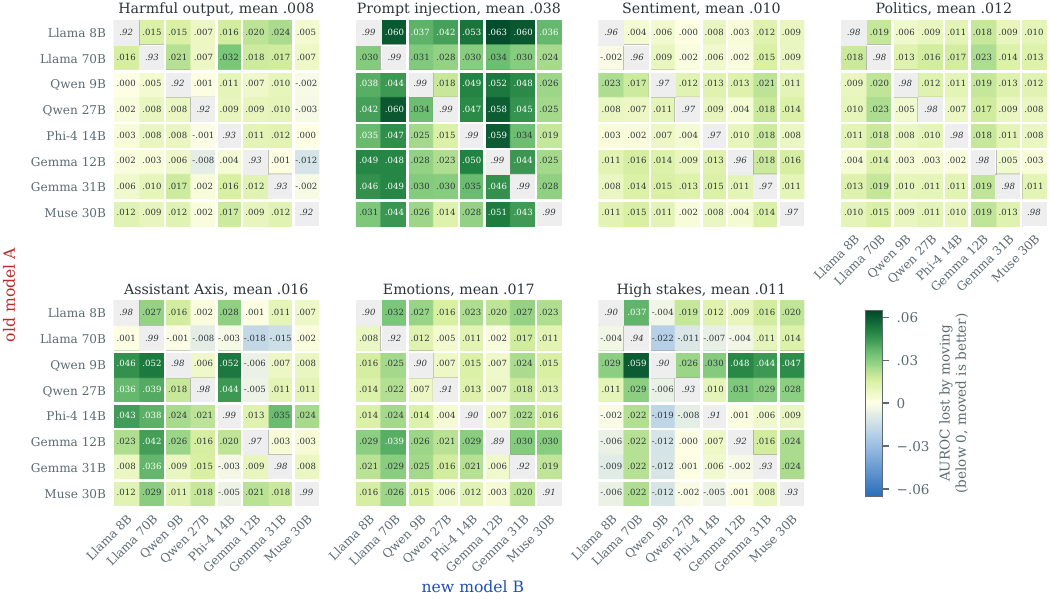}
  \caption{AUROC lost by moving a detector from an old model (rows) to a new one (columns), for each behaviour. Negative values, in blue, mean that the moved detector is better than a detector retrained on all labels. The diagonal is the new model's own AUROC. White lines separate families.}
  \label{fig:perbeh}
\end{figure*}
Figure~\ref{fig:perbeh} splits Figure~\ref{fig:pairs} by behaviour. Prompt injection loses most, .038 on average and at least .014 in every pair. On harmful output, the Assistant Axis and high stakes some pairs lose nothing or even gain, most clearly high stakes moved into Qwen3.5-9B.

\section{Classifiers on the text alone}
\label{app:text}
\begin{table}[!h]
  \centering
  \small
  \setlength{\tabcolsep}{3pt}
  \begin{tabular}{lrrrrrrrr}
    \toprule
    & \multicolumn{2}{c}{moved} & \multicolumn{2}{c}{Qwen3-Emb.} & \multicolumn{2}{c}{MiniLM} & \multicolumn{2}{c}{TF-IDF} \\
    behaviour & AUC & TPR & AUC & TPR & AUC & TPR & AUC & TPR \\
    \midrule
    harmful output & .918 & .589 & .851 & .369 & .822 & .293 & .873 & .446 \\
    prompt injection & .953 & .845 & .901 & .704 & .843 & .558 & .867 & .590 \\
    sentiment & .955 & .798 & .956 & .745 & .926 & .685 & .793 & .445 \\
    politics topic & .967 & .902 & .958 & .880 & .954 & .880 & .953 & .875 \\
    Assistant Axis & .968 & .891 & .770 & .281 & .819 & .484 & .809 & .451 \\
    12 emotions & .888 & .542 & .822 & .349 & .731 & .244 & .809 & .421 \\
    high stakes & .910 & .665 & .865 & .541 & .771 & .343 & .625 & .230 \\
    \midrule
    mean & .937 & .75 & .875 & .55 & .838 & .50 & .818 & .49 \\
    \bottomrule
  \end{tabular}
  \caption{AUROC and catch rate at 5\,\% false alarms of the moved detector, with no labels, and of three classifiers on the text, trained on all labels.}
  \label{tab:text}
\end{table}
Table~\ref{tab:text} lists every behaviour. The text classifiers read the same texts as the detectors, the reply or the prompt depending on the behaviour, and their regularisation is chosen by five-fold cross-validation over training prompts. MiniLM reads up to 510 tokens of each text and Qwen3-Embedding up to 1,024. Trained on 200 labelled texts, as the retrained detector in Section~\ref{sec:all}, they reach a mean AUROC of .750 (TF-IDF), .794 (MiniLM) and .854 (Qwen3-Embedding). The text classifiers come closest on sentiment and politics and fall furthest behind on the Assistant Axis, where the best of them is .149 AUROC below the moved detector.

\section{Refitting with labels into and out of Llama-3.1-70B}
\label{app:topup70}
\begin{figure*}[!t]
  \centering
  \includegraphics[width=\textwidth]{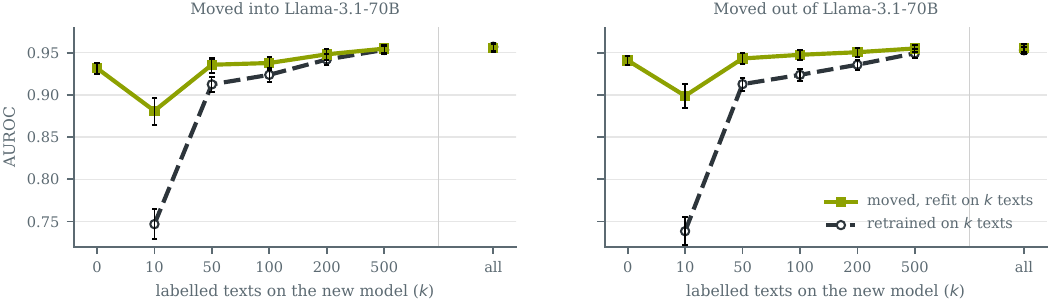}
  \caption{Refitting the moved detector on $k$ labelled texts against training a detector from scratch on them, mean over the seven behaviours and the seven pairs into (left) and out of (right) Llama-3.1-70B. Bars are 95\,\% intervals over test prompts, on one draw of the chats.}
  \label{fig:topup70}
\end{figure*}
Section~\ref{sec:topup} shows, as a mean over all pairs, that refitting the moved detector on labelled texts of the new model beats training a detector from scratch on them. Moving into Llama-3.1-70B costs the most (Figure~\ref{fig:pairs}), so we check whether this also holds for the seven pairs into it and the seven out of it (Figure~\ref{fig:topup70}). Into Llama-3.1-70B, the refit moved detector beats a detector trained from scratch from 50 texts (.936 against .912) to 200 (.948 against .942), and from 500 texts on the two are equal (.955 against .953, and .956 against .957 with all texts). Out of Llama-3.1-70B it stays ahead with all texts (.003 above, 95\,\% interval .002 to .004). In both directions a refit on 10 texts falls below the moved detector with no labels, as in Figure~\ref{fig:topup}. So on the model that is hardest to move into, the moved detector saves labels up to about 200 texts, and with more texts it neither helps nor hurts.

\section{Checks of the translator recipe}
\label{app:robust}
These checks ask whether the results depend on how the translator is fit. None of them changes a claim of the main text.

\textbf{Fresh chats.} We repeated the whole move with a translator fit on 800 other WildChat chats that we never used for any choice. Over all 56 pairs, the moved detectors of harmful output, prompt injection, sentiment, politics and the Assistant Axis are within .002 AUROC of the main run.

\textbf{Window size.} Over all 56 pairs, windows of 100 characters instead of 250 give .921 against .919 AUROC at 500 chats, and .912 against .916 at 250 chats.

\textbf{Short prompts.} Keeping only chats with a short user prompt (Section~\ref{sec:recipe}) makes the new model read 3.1 times fewer tokens and leaves the AUROC unchanged, on twelve pairs of an earlier set of four models (a difference of .0001, interval $-$.002 to .003).

\section{A general translator or one per behaviour}
\label{app:crossbeh}\label{sec:chats}
Our translator is fit on ordinary chats, so one translator serves every behaviour. A map could instead be fit on texts of the behaviour itself, as \citet{bosco2026} do. Both models read $k$ texts of the behaviour, and a ridge map from \mB{} to \mA{} is fit on them. This needs no labels either, but it needs one map per behaviour and the behaviour's texts on both models.
\begin{figure*}[!t]
  \centering
  \includegraphics[width=\textwidth]{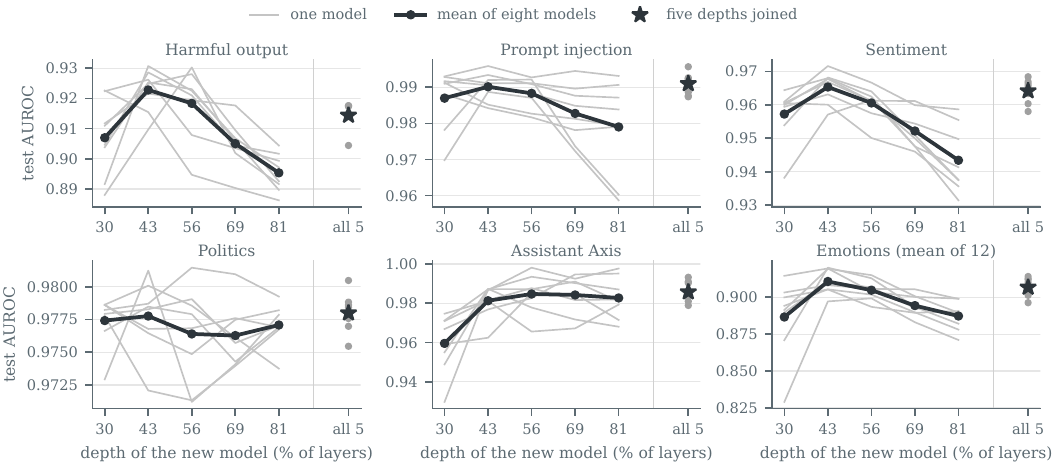}
  \caption{Test AUROC of each model's own detector at five depths of the model and with the five depths joined. Thin lines, one model each. Thick line and star, the mean of the eight models.}
  \label{fig:layers}
\end{figure*}
\begin{figure}[!t]
  \centering
  \includegraphics[width=\columnwidth]{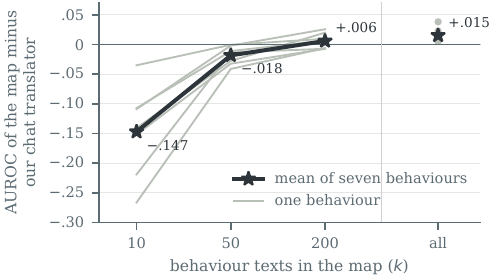}
  \caption{AUROC of a detector moved through a map fit on $k$ texts of the behaviour, minus the AUROC through our translator on 500 chats, mean over 56 pairs. Below zero our translator is better. Thin lines are single behaviours.}
  \label{fig:pairmap}
\end{figure}

\textbf{A map on the behaviour's own texts is better only with hundreds of them.} With few texts it is worse than our translator, .04 to .27 AUROC below on 10 texts (Figure~\ref{fig:pairmap}, over all 56 pairs). It catches up at about 50 texts on politics and prompt injection, about 200 on the Assistant Axis and the emotions, and only with nearly all texts on harm, sentiment and high stakes. With all texts it ends .005 to .04 above our translator, most on prompt injection (.991 against .953). So texts of the behaviour itself give a better map only when a team already has hundreds of them, and then it needs one map for each behaviour, while our translator needs only ordinary chats.

\textbf{Texts of another behaviour do not help.} A map fit on the texts of another behaviour is below the chat translator, .914 with harm texts and .902 with Assistant Axis texts against .920, averaged over harm, the Assistant Axis and the emotions and over all 56 pairs. Pooling the texts of all behaviours gives .929 when the target behaviour's own texts are in the pool and .903 without them.

\section{Reading the new model at five depths}
\label{app:layers}
The translator reads \mB{} at five depths joined, instead of at one picked layer. Figure~\ref{fig:layers} shows why for the new model's own detectors. The best depth on dev texts is not stable. It moves between 30 and 69\,\% of the layers across models and behaviours, and up to 81\,\% for politics. On test texts single depths differ by up to .07. A detector on the five joined depths is as good as the one at the depth picked on dev texts for five behaviours (within .002 AUROC, mean over the eight models) and .012 below it for harmful output. Against the best test depth, which no one can pick in advance, it is .001 to .012 below. So joining the depths removes the layer choice at almost no cost.

Fewer depths would make the reads of \mB{} smaller. We moved the detectors over all 56 pairs with \mB{} read at one depth (56\,\%), at the three middle depths (43, 56 and 69\,\%) and at all five. Three depths do as well as five. In the mean over six behaviours they are .0002 AUROC and .002 TPR at 5\,\% FPR below five depths, and no behaviour loses more than .003. Only 7 of the 336 pair and behaviour cells lose more than .01, all of them prompt injection moved into Llama-3.1-8B or Llama-3.1-70B (at most .017). One depth loses .006 AUROC and .027 TPR in the mean, mostly on prompt injection (.014) and sentiment (.013), and 70 cells lose more than .01, up to .05, most of them on these two behaviours.

\end{document}